\documentclass[11pt,letterpaper]{mystyle}

\usepackage{bm}
\usepackage{wrapfig}
\usepackage{array}
\usepackage{makecell}
\usepackage{multirow}
\usepackage{float} 
\usepackage{fontawesome5}
\usepackage{subcaption}
\usepackage{tikz}
\usetikzlibrary{arrows.meta,positioning,fit,calc,backgrounds,patterns,decorations.pathreplacing}
\usepackage{pgfplots}
\pgfplotsset{compat=1.18}
\usepackage[noabbrev,nameinlink]{cleveref}

\makeatletter
\renewcommand\paragraph{\@startsection{paragraph}{4}{\z@}%
  {0.7ex \@plus.2ex \@minus.2ex}%
  {-1em}%
  {\normalfont\normalsize\bfseries\maybe@addperiod}}
\newcommand{\maybe@addperiod}[1]{#1\@addpunct{.}}
\makeatother

\NewDocumentCommand{\papertablestyle}{O{\fontsize{8.8}{10.8}\selectfont} O{5.5pt}}{%
  #1%
  \setlength{\tabcolsep}{#2}%
  \setlength{\aboverulesep}{0.5ex}%
  \setlength{\belowrulesep}{0.75ex}%
  \renewcommand{\arraystretch}{1.16}%
}
\newcommand{\finding}[2]{%
    \begin{tcolorbox}[
        colback=white!90!gray,
        colframe=teal!60!black,
        arc=5pt,
        boxsep=5pt,
        left=10pt,
        right=10pt,
        top=2pt,
        bottom=2pt,
        boxrule=0.8pt,
        drop shadow=gray!50!white,
        enhanced jigsaw,
    ]
    #2
    \end{tcolorbox}%
}
\begin{document}
\newcommand{\best}[1]{{\bfseries #1}}

\newcolumntype{Y}{w{c}{5.3em}}
\begin{abstractbox}
{\sffamily\bfseries\LARGE\color{black}
LLaVA-OneVision-2.5: Towards Codec-Native Full-Frame-Rate Streaming Intelligence\par}

\vspace{10pt}
{\sffamily\bfseries\large\color{black}\noindent
\raisebox{-6.2pt}{\includegraphics[height=0.65cm]{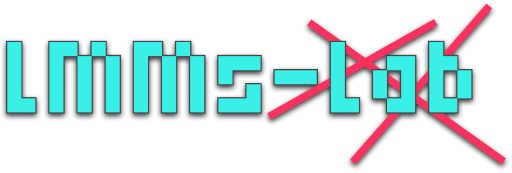}}\hspace{0.3em}Glint Lab, MVP Lab\par}
\vspace{15pt}

\noindent High-frame-rate visual perception is important for computer-use agents and embodied AI. For example, GPT-6.3 Astra can perceive motion directly from video and revisit key moments at a higher frame rate. This requires efficient encoding of dense visual inputs and continuous perception during response generation. To this end, we present \textbf{LLaVA-OneVision-2.5 (OV2.5)}, a family of 4B and 9B multimodal models that unify offline and streaming video understanding with shared weights and support full-frame-rate streaming at up to 30 fps through codec-based tokenization. Specifically, \textbf{Adaptive Peak-Canvas (APC)} uses coding costs from the video bitstream to select the most active block at each spatial location across frames, ensuring full spatial coverage within a fixed visual token budget. During streaming inference, \textbf{fork-and-commit duplex inference architecture} allows the parent stream to continuously process incoming frames while a forked decoder generates a response, which is then committed to the parent stream's memory. With codec-based tokenization, OV2.5-9B outperforms Qwen3.5-9B with uniform frame sampling on 22 of 23 offline video benchmarks. On 10 benchmarks, it matches or exceeds Qwen3.5-9B's best score with a 2.3--24.1$\times$ reduction in visual token count. For streaming video understanding, OV2.5-9B achieves an overall score of 72.0 on OVO-Bench, outperforming MOSS-VL-11B (70.2). On RefSpatial-Bench, a spatial referring benchmark for robotics, OV2.5-9B surpasses Qwen3.5-9B by 21.4 points (61.4 vs. 40.0). At an input rate of 1 fps, fork-and-commit reduces peak frame delay during 2,048-token responses from 25.2\,s to 187\,ms. We release our code, data, and model weights to facilitate future research.

\vspace{14pt}
{\small
\noindent
\textsf{\textbf{Date:}} December 24, 2026\\
\textsf{\textbf{Code:}} \url{https://github.com/EvolvingLMMs-Lab/LLaVA-OneVision-2.5}\\
\textsf{\textbf{Data:}} \url{https://huggingface.co/collections/lmms-lab-encoder/llava-onevision-25-data}\\
\textsf{\textbf{Model:}} \url{https://huggingface.co/collections/lmms-lab-encoder/llava-onevision-25}\\
\textsf{\textbf{Website:}} \url{https://evolvinglmms-lab.github.io/LLaVA-OneVision-2.5}
}

\end{abstractbox}

\begin{figure}[t!]
\centering
\includegraphics[width=\linewidth]{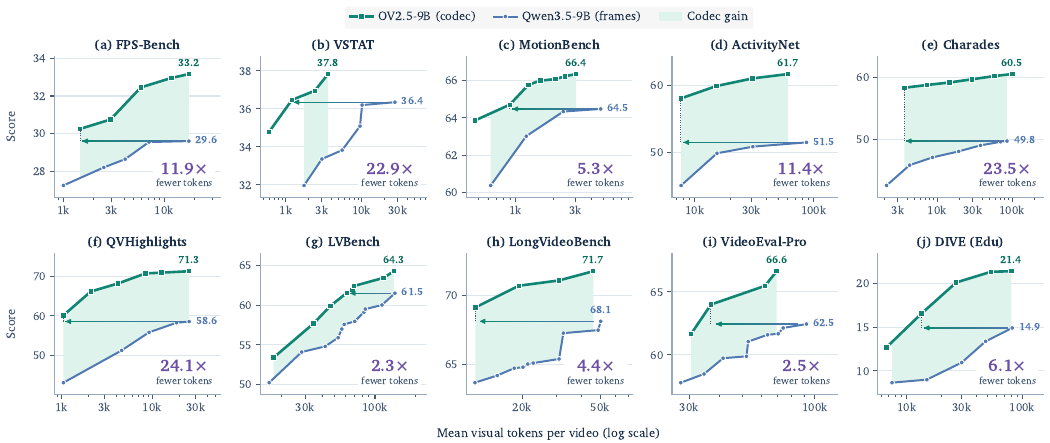}

\vspace{-3mm}
\caption{\textbf{Codec input reaches higher accuracy with far fewer visual tokens.}
Score vs.\ mean visual tokens per video input (log scale) for OV2.5-9B (codec)
and Qwen3.5-9B (uniform frames) on ten benchmarks covering high-FPS motion
(a--c), temporal grounding (d--f), and long and dense video (g--j). Lines trace
each model's Pareto frontier over its evaluated settings; dominated settings are
omitted. Teal labels show peak codec scores. Arrows compare the token budget at
Qwen3.5-9B's peak score with the lowest tested codec budget that matches or
exceeds it. Purple labels give the ratio of these budgets. In (a), (d)--(f),
and (h), even the smallest tested codec budget suffices.}
\vspace{-3mm}
\label{fig:codec-pareto}
\end{figure}

\section{Introduction}
\label{sec:introduction}

Understanding real-world video, from hour-long offline queries to live 30\,fps
interaction, requires resolving rapid, localized motion alongside global scene
context. Yet many open-weight vision-language models (VLMs), including
Qwen3-VL \citep{bai2025qwen3vl}, Qwen3.5 \citep{qwenteam2026qwen35},
Molmo2 \citep{clark2026molmo2}, and VideoChat3 \citep{li2026videochat3},
still rely on uniform frame sampling for video tokenization. Under this sampling scheme, the number of visual tokens grows linearly
with the sampling rate, forcing offline models to trade off temporal
resolution against video duration within a fixed context budget.
In streaming settings, recent assistants such as VideoChat3
\citep{li2026videochat3}, JoyAI-VL \citep{yao2026joyaivl}, and MOSS-VL
\citep{wang2026mossvl} typically operate at 1--4\,fps, making it
difficult to capture rapid motion and transient events. 
To address this limitation, recent proprietary models, such as GPT-6.3 Astra~\citep{openai2026gpt63astra}, employ agentic, multi-pass video analysis, selectively revisiting critical moments at higher frame rates. However, continuous perception in dynamic environments requires capturing transient events before their relevance is known. Developing a unified, single-pass visual representation that supports both dense offline video understanding and real-time streaming at 30 fps remains an open challenge.

Codec-aligned tokenization offers a promising way to bridge this gap by leveraging motion and residual information already encoded in the video bitstream to capture finer temporal details within the same visual token budget. OneVision-Encoder
\citep{tang2026onevisionencoder} introduces codec-guided patch selection at the
vision-encoder level, and LLaVA-OneVision-2 (OV2.0) \citep{an2026llavaov2}
extends it to an end-to-end VLM via I/P canvases, yielding substantial gains on
high-frequency motion and temporal grounding. Subsequent codec-native models, such as Mage-VL \citep{yang2026magevl} and CoVisco \citep{liu2026covisco}, further demonstrate the effectiveness of bitstream cues for video understanding. Despite this progress, extending OV2.0 to unify offline and streaming video understanding reveals two interrelated limitations. The first challenge concerns \emph{visual representation}. OV2.0's \emph{Readiness} policy relies on clip-wide bit-cost thresholds and selects blocks across each group without spatial constraints. Clip-wide thresholding leads to unpredictable token counts and prevents causal streaming. Meanwhile, unconstrained block selection overemphasizes high-motion regions, creating spatial blind spots that impair fine-grained perception. Alternative approaches based on fixed-group canvas packing \citep{yang2026magevl} or non-causal cross-segment compression \citep{liu2026covisco} also fall short of jointly ensuring exact token budgets, full spatial coverage, and causal full-frame-rate streaming. The second challenge concerns \emph{streaming execution and training}. MOSS-VL \citep{wang2026mossvl} uses separate weights for offline and streaming inference, while Mage-VL \citep{yang2026magevl} pairs a frozen LLM with an auxiliary trigger operating on sliding windows at 1 fps. Some systems suspend visual processing during response generation, while others fragment responses across time steps, disrupting sequence-level supervision and hindering joint training with large-scale offline video QA datasets.

In this paper, we present \textbf{LLaVA-OneVision-2.5 (OV2.5)}, a unified multimodal model for offline video understanding and causal streaming at up to 30\,fps. Built on OneVision-Encoder ViT and Qwen3.5, OV2.5 uses a single set of weights and a shared block-aligned visual interface to preserve native visual fidelity across images, documents, and 2D/3D spatial tasks without introducing an abstract-token bottleneck. To address the representation and execution challenges of high-frame-rate video understanding, we introduce two complementary designs. First, we introduce \textbf{Adaptive Peak-Canvas (APC)}, a codec-native tokenization scheme that combines uniform anchor placement, bit-cost-adaptive temporal allocation, and spatially complete block selection within each temporal window. APC ensures a fixed token budget and full spatial coverage while preserving the original spatiotemporal geometry of the video. Controlled ablations at the 4B scale show that APC consistently achieves lower validation perplexity than the \emph{Readiness} policy of OV2.0 under matched token budgets. The same tokenization scheme supports causal streaming at up to 30\,fps with bounded latency and no future lookahead. Second, we propose a \textbf{fork-and-commit duplex inference architecture} that decouples continuous visual perception from response generation, enabling responsive streaming interactions while preserving offline reasoning capabilities. A persistent parent stream processes incoming codec canvases and determines when to respond. Once triggered, a child decoder forks from a frozen snapshot of the parent's KV cache and generates a complete response while the parent continues to process incoming frames. The response is then committed to the parent context as memory~\citep{liu2026univia}. By preserving response integrity, this mechanism allows offline video QA and causal streaming interactions to share a unified sequence format. We further introduce \textbf{Segment-Balanced Focal Loss (SBFL)} to mitigate the pronounced imbalance between silent steps and response triggers during joint training.

Extensive evaluations at the 4B and 9B scales demonstrate that OV2.5 advances both the accuracy and efficiency of video understanding. For offline video understanding, OV2.5-9B outperforms Qwen3.5-9B on 22 of 23 benchmarks, delivering substantial gains on widely used benchmarks such as QVHighlights (+12.7 mIoU), EgoSchema (+10.8), and MVBench (+10.1). More importantly, across ten benchmarks, codec-based OV2.5-9B matches or exceeds the peak performance of Qwen3.5-9B with uniform frame sampling while using \(2.3\text{--}24.1\times\) fewer visual tokens~(Figure~\ref{fig:codec-pareto}). For streaming video understanding, OV2.5-9B scores 72.0 on OVO-Bench and 30.7 on StreamArena\textsubscript{Pro}, while OV2.5-4B matches MOSS-VL-11B on OVO-Bench. OV2.5 also retains strong image and document understanding capabilities and substantially improves spatial reasoning, with OV2.5-9B outperforming Qwen3.5-9B by 21.4 points on RefSpatial-Bench and 4.7 points on EmbSpatial. Controlled experiments highlight the complementary benefits of our two core designs. APC consistently improves representation quality under matched token budgets, achieving lower validation perplexity across all 143 evaluated checkpoints. Fork-and-commit enables continuous perception during response generation, reducing peak frame perception delay by a factor of \(135\text{--}137\) relative to serial execution for 2,048-token responses and sustaining up to 15\,fps without missed frame deadlines for 128-token responses. We summarize our main contributions as follows:

\begin{itemize}[leftmargin=1.4em,topsep=0.2em,itemsep=0.15em]
    \item We introduce \textbf{Adaptive Peak-Canvas (APC)}, a codec-native tokenization scheme that enables efficient high-frame-rate video encoding while ensuring full spatial coverage under a fixed token budget. APC supports both offline video understanding and causal streaming at up to 30\,fps.

    \item We propose a \textbf{fork-and-commit duplex inference architecture} that enables continuous visual perception during response generation. A unified sequence formulation and \textbf{Segment-Balanced Focal Loss (SBFL)} enable joint training on offline and streaming tasks with a single set of model weights.

    \item Extensive evaluations demonstrate that OV2.5 achieves \textbf{leading performance among open models across offline video understanding, live streaming, and spatial reasoning} at both the 4B and 9B scales. OV2.5-9B outperforms Qwen3.5-9B on 22 of 23 offline video benchmarks and surpasses MOSS-VL-11B on multiple streaming video understanding benchmarks.

    \item We release \textbf{LLaVA-OneVision-2.5-Streaming-Data}\footnote{\url{https://huggingface.co/datasets/mvp-lab/LLaVA-OneVision-2.5-Streaming-Data}}, comprising 391.5K streaming QA pairs across 95K full-length videos totaling 12.6K hours. Timestamps for both questions and answers provide explicit supervision for \emph{what to answer} and \emph{when to respond}. We also release our model weights and code to advance research in streaming multimodal intelligence.
\end{itemize}

\section{Method}
\label{sec:method}

\subsection{Adaptive Peak-Canvas Codec-Stream Tokenization}
\label{sec:codec}

\begin{figure}[t]
\centering
\includegraphics[width=\linewidth]{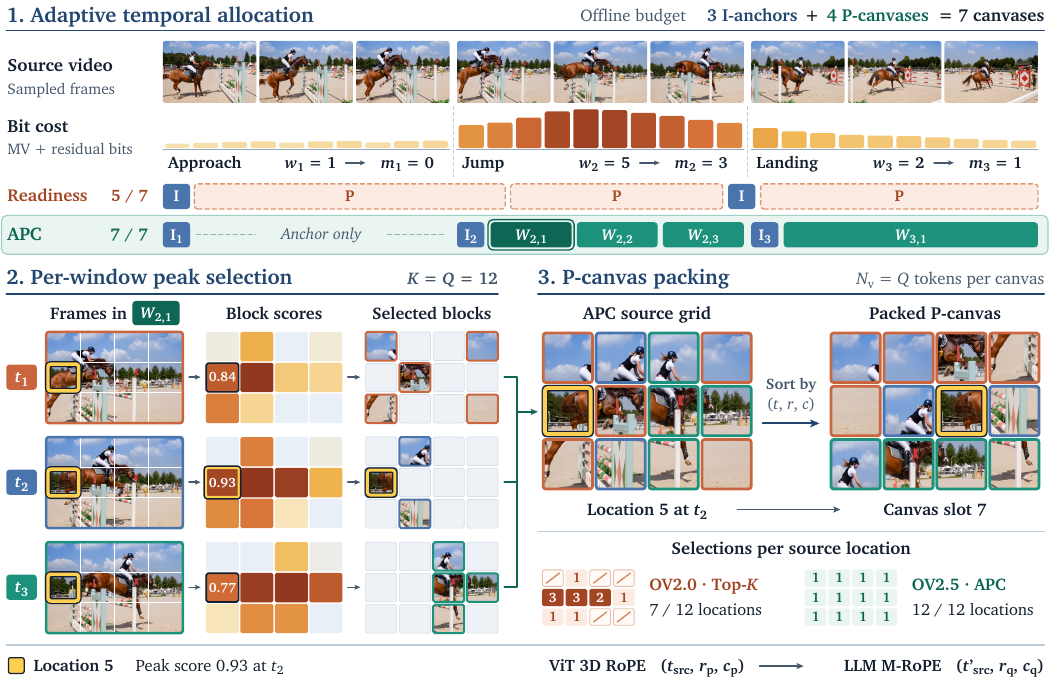}
\vspace{-7mm}
\caption{\textbf{Overview of Adaptive Peak-Canvas (APC).}
\textbf{(1) Adaptive temporal allocation.}
APC allocates P-windows according to the motion demand estimated from
codec bit costs. In the example, three I-anchors and four P-canvases
meet the seven-canvas budget, while OV2.0 Readiness uses five canvases.
\textbf{(2) Per-window peak selection.}
For each source-grid location \(q\), APC selects the highest-scoring
frame \(t_q^\star=\arg\max_{t\in W_{2,1}}s_{t,q}\). With \(K=Q=12\),
APC covers all 12 locations, whereas OV2.0 global Top-\(K\) covers seven.
\textbf{(3) P-canvas packing.}
APC sorts the selected blocks by \((t_q^\star,r_q,c_q)\) and packs them
into a P-canvas with \(N_v=Q\) visual tokens. For example, source
location 5 at \(t_2\) maps to canvas slot 7. ViT 3D RoPE uses source
patch coordinates, while LLM M-RoPE uses source block coordinates and
chronologically reindexed frame indices.}    
\vspace{-3mm}
\label{fig:codec-pwindow}
\end{figure}

Video coding bitstreams enable vision-language models to inspect densely sampled source frames under a fixed visual-token budget, circumventing both the linear cost of dense uniform sampling and the motion loss of sparse 1--4\,fps sampling.
Building on the codec-aligned I/P canvas interface of LLaVA-OneVision-2 (OV2.0) \citep{an2026llavaov2,tang2026onevisionencoder}, where \textbf{I-canvases} preserve full RGB anchor frames and \textbf{P-canvases} pack motion-selected RGB blocks into a single-frame budget of \(N_v = Q\) visual tokens, LLaVA-OneVision-2.5 (OV2.5) replaces OV2.0's \emph{Readiness} policy with \textbf{Adaptive Peak-Canvas (APC)} (Figure~\ref{fig:codec-pwindow}).
In OV2.0, \emph{Readiness} relies on threshold-based variable-length buffering and group-wide Top-\(K\) ranking, leading to unpredictable canvas counts, redundant motion hotspots with spatial blind spots, and non-causal buffering.
To address these limitations, APC operates under an exact budget of \(C\) canvases by coupling two complementary mechanisms: allocating more localized P-windows to high-activity segments, and selecting the highest-scoring frame's block at each spatial location within a window.
In the remainder of this section, we detail bitstream bit-cost extraction, adaptive window allocation, spatially complete block selection, 3D M-RoPE canvas packing, and their unified formulation across offline and online video.

\paragraph{Bitstream bit-cost extraction}

Each canvas aligns with the 2D patch grid of a preprocessed RGB frame: an
\(H_p \times W_p\) grid of \(16\times 16\)-pixel patches is partitioned into
\(Q = H_b \times W_b\) contiguous \(3\times 3\)-patch blocks (\(48\times 48\)
pixels, with \(H_b = H_p/3\) and \(W_b = W_p/3\)), which are subsequently
merged into \(N_v = Q\) visual tokens via the projector's \(3\times 3\) spatial
pooling. Rather than computing optical flow or pixel-space frame differences,
APC extracts coding bit-costs directly from the video decoder bitstream at
negligible overhead, capturing both motion-vector and residual bit expenditures
relative to reference frames. For each
candidate frame \(t\), decoder bits aligned to the preprocessed RGB grid are
aggregated within each \(16\times 16\)-pixel patch \(p\) to obtain the raw
patch cost \(x_{t,p} \ge 0\). To suppress heavy-tailed bitrate spikes across
codecs and quantization regimes, we apply \(\log(1 + x_{t,p})\) compression,
followed by framewise 99th-percentile (\(\mathrm{P}_{99}\)) normalization and
clipping to \([0, 1]\). Finally, max-pooling these normalized values over each
\(3\times 3\)-patch block \(q \in \{1,\dots,Q\}\) yields the frame-level block
bit-cost \(b_{t,q} \in [0, 1]\).

\paragraph{Anchor placement and adaptive window allocation}
Given an offline clip, a target budget of \(C\) canvases, and \(I\) anchors
(\(I \le C\)), we uniformly sample candidate
frames across the clip and partition them into \(I\) contiguous segments
\{\(\mathcal{T}_1, \dots, \mathcal{T}_I\)\} of nearly equal length. The leading
frame of each segment \(\mathcal{T}_i\) is retained as a full I-canvas,
guaranteeing uniform temporal coverage across the clip. 

We allocate the \(C-I\) P-canvases across segments according to their
estimated motion activity. For each segment \(i\), we estimate motion
activity by summing the block-level bit-cost weights:
\[w_i = \sum_{t \in \mathcal{T}_i} \sum_{q=1}^{Q} b_{t,q}.\]
Segment \(i\) is assigned an integer number \(m_i \in [m_{\min},m_{\max}]\)
of P-windows, each producing one P-canvas. In the offline setting,
\(m_{\min}=0\) and \(m_{\max}=7\), and the allocation is feasible when
\(C-I \le I\,m_{\max}\). A segment assigned no P-windows retains only its
I-anchor. We initialize \(m_i=m_{\min}\) for all segments and allocate the
remaining P-canvases greedily. At each iteration, we increment \(m_i\) for
the segment with the highest priority among those with \(m_i<m_{\max}\).
The priority of a segment decreases with the number of
windows assigned to it and is defined as follows:
\begin{equation}
    \operatorname{priority}(i) = \frac{w_i}{m_i - m_{\min} + 1},
    \label{eq:apw-priority}
\end{equation}
until \(\sum_{i=1}^{I} m_i = C - I\). For each segment with \(m_i > 0\), its
non-anchor candidate frames are partitioned evenly by frame index into \(m_i\)
contiguous P-windows \(\{\mathcal{W}_{i,1}, \dots, \mathcal{W}_{i,m_i}\}\),
each yielding one P-canvas. This deterministic schedule strictly satisfies the
exact budget \(C = I + \sum_{i=1}^{I} m_i\) while concentrating temporal
resolution on high-activity intervals.

\begin{figure}[t]
\centering
\includegraphics[width=\linewidth]{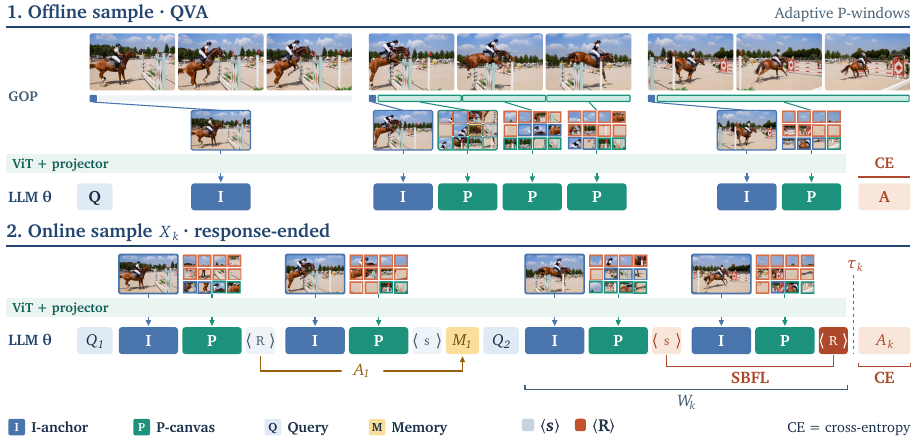}
\vspace{-7mm}
\caption{\textbf{Unified offline and online training in LLaVA-OneVision-2.5.}
One model \(\theta\) (ViT + LLM) and one sample format serve both cases.
Offline videos are split into contiguous GOPs, each an I-anchor followed by
\(m_i\) adaptive P-canvases (\(0 \le m_i \le 7\); 0--3 illustrated) assembled
from localized P-windows; the answer \(A\) is trained with cross-entropy (CE).
An online sample \(X_k\) follows the streaming layout up to the response time
\(\tau_k\), so its prefix equals the snapshot \(S_t\) seen at inference; \(A_k\) is trained with CE and SBFL balances
\(\langle s\rangle\)/\(\langle R\rangle\).}
\vspace{-3mm}
\label{fig:ov25-framework}
\end{figure}

\paragraph{Spatially complete per-window block selection}

As shown in Figure~\ref{fig:codec-pwindow}, within each P-window \(\mathcal{W}\), block weights \(b_{t,q}\) are rescaled
using the window's 1st and 99th percentiles and clipped to \([0, 1]\) to
enhance local temporal contrast, yielding window-normalized scores \(s_{t,q}\).
Rather than jointly ranking \((t, q)\) pairs across the window, which
repeatedly samples high-energy regions across timestamps, APC eliminates temporal redundancy
by assigning each spatial block location
\(q = (r_q, c_q) \in \{1,\dots,H_b\} \times \{1,\dots,W_b\}\) to its single
peak-scoring source frame:
\begin{equation}
    t_q^\star = \operatorname*{arg\,max}_{t \in \mathcal{W}} s_{t,q},
    \qquad \forall\, q \in \{1,\dots,Q\}.
    \label{eq:apw-peak}
\end{equation}
In the default full-canvas setting (\(K=Q\)), APC extracts the
\(3\times 3\)-patch RGB block at each spatial location \(q\) from its
peak-scoring frame \(t_q^\star\), ensuring complete coverage of the source
grid. For example, a \(720\times384\) frame
yields \(Q=15\times8=120\) blocks.
When \(K<Q\), APC prioritizes spatial locations using the exponentially
discounted score \(a_{t,q}=\lambda a_{t-1,q}+s_{t,q}\), with
\(\lambda=0.85\) and \(a_{0,q}=0\). It selects the highest-scoring
locations as seeds, expands the selection to their immediate spatial
neighbors, and fills any remaining slots in descending order of the
final score \(a_{|\mathcal{W}|,q}\). Each selected block is still extracted
from its peak-scoring frame \(t_q^\star\). At \(K=Q\), the selection is
exactly \(\{(t_q^\star,q)\}_{q=1}^{Q}\).

\paragraph{Canvas packing and spatiotemporal positional encoding}

To construct the 2D P-canvas for the visual encoder, the selected \(3\times 3\)
blocks are sorted lexicographically by source frame index and block coordinates
\((t_q^\star, r_q, c_q)\), and packed sequentially into row-major canvas slots
while preserving each block's internal \(3\times 3\) patch layout. Although
blocks from different frames occupy reassigned slots on the packed canvas,
every \(16\times 16\) patch retains its original integer source coordinates
\((t_{\mathrm{src}}, r_p, c_p)\), specifying its source frame index and 2D
patch row and column. The OneVision ViT applies 3D Rotary Position Embeddings
(3D RoPE) directly to \((t_{\mathrm{src}}, r_p, c_p)\) rather than canvas-slot
indices, preserving native spatiotemporal geometry during visual
self-attention. After the projector merges each \(3\times 3\) block into a single visual token, the Qwen3.5 backbone applies Multimodal RoPE
(M-RoPE). The spatial coordinates are the block's source-grid coordinates,
\((r_q,c_q)=(\lfloor r_p/3\rfloor,\lfloor c_p/3\rfloor)\). The temporal
coordinate is obtained by mapping the distinct selected source frame indices
to consecutive integers in chronological order (\textit{e.g.},
\((0,30,60)\mapsto(0,1,2)\)) and adding the sequence offset. Timestamps in
seconds are supplied through short text prompts. By default, they are
computed from frame indices and the video frame rate. For timestamp-sensitive
evaluations, they are derived directly from the presentation timestamps (PTS)
stored in the video container.

\paragraph{Shared tokenization for offline and online video}

Because P-canvas assembly depends solely on candidate frames within a bounded
window \(\mathcal{W}\) and preserves the same \(N_v\)-token geometry and
3D M-RoPE coordinate semantics as I-canvases and raw RGB frames, offline and
online video share a unified tokenization operator and visual interface. Specifically, offline APC allocates \(m_i\)
adaptive P-windows across clip-wide segments under a global budget of \(C\)
canvases via Eq.~\ref{eq:apw-priority}. In contrast, online APC operates at a
fixed one-second cadence (\(I=1, m=1\) per second), leveraging all \(F\)
arriving frames (\textit{e.g.}, 24 or 30\,fps) up to the current window
boundary to emit a constant-budget \(2N_v\)-token pair \((I_t, P_t)\) with
zero future lookahead and bounded latency.

\subsection{Unified Offline--Online Training with Full-Frame-Rate Codec Streaming}
\label{sec:streaming}

Existing streaming VLMs typically accommodate live video by downsampling inputs
to 1--4 fps or attaching an auxiliary trigger module, thereby sacrificing
fine-grained temporal fidelity. In contrast,
LLaVA-OneVision-2.5 unifies offline and online video understanding within a
single model parameterized by \(\theta\).
As illustrated in Figure~\ref{fig:ov25-framework}, streaming interactions
during training are serialized into standard autoregressive sequences, jointly
packed with offline samples, and trained with cross-entropy (CE) on answer
tokens and Segment-Balanced Focal Loss (SBFL) on control tokens.

\paragraph{Full-frame-rate streaming canvases}

A live video stream is processed in discrete one-second steps, instantiating the causal \(I=1, m=1\) schedule. At step \(t\), the codec ingests all \(F\)
arriving frames and emits an I-anchor \(I_t\)
from the initial frame alongside a P-canvas \(P_t\) constructed from frames
\{2,\dots,F\} via Eq.~\ref{eq:apw-peak}. Each spatial block in \(P_t\) is drawn
from its peak bit-cost frame \(t_q^\star\) within the window, preserving the
exact token geometry and coordinate metadata of offline APC. Consequently,
every incoming frame is inspected while the visual budget remains constant at
\(2N_v\) tokens per second regardless of \(F\). By contrast, uniform sampling
at \(f\)\,fps incurs \(fN_v\) tokens per second while discarding the remaining
\(F-f\) frames.

\paragraph{One sample format for offline and online training}

As shown in Figure~\ref{fig:ov25-framework}, training requires no runtime forking: both offline and online
examples are serialized into standard autoregressive sequences and jointly
packed into the same batches. An \emph{offline QVA
sample} places the question \(Q\) ahead of the video's APC canvases,
supervising the answer \(A\) with standard cross-entropy. An \emph{online
response-ended sample} \(X_k\) follows the one-second streaming layout and
terminates at the \(k\)-th response time \(\tau_k\):
\begin{equation}
    X_k = \bigl[\,
    \underbrace{\ldots,\, I_t,\, P_t,\, d_t,\, \ldots,\,
    I_{\tau_k},\, P_{\tau_k},\, \langle R\rangle}_{\text{prefix} \;=\; S_{\tau_k}}
    ,\; A_k \,\bigr].
    \label{eq:online-sample}
\end{equation}
For each earlier response \(j\) triggered before \(\tau_k\), \(X_k\) retains
only its \(\langle R\rangle\) token at \(\tau_j\) and inserts the corresponding
memory \(M_j\) after a simulated generation delay, while responses not yet
completed by \(\tau_k\) are omitted. Consequently, the prefix preceding \(A_k\)
exactly matches the snapshot \(S_{\tau_k}\) observed by a forked child during
inference. Supervision is restricted to \(A_k\) and the control tokens within
the active segment \(\mathcal{W}_k\), whereas canvases, queries, inserted
memories \(M_j\), and earlier control tokens are masked from the loss.
Decomposing multi-response dialogues into one sample per \(\tau_k\) ensures
that no training instance observes future frames.

\paragraph{Training objective}
To avoid double-counting earlier turns in multi-response dialogues, the control
loss on \(X_k\) is computed solely over its active segment:
\begin{equation}
    \mathcal{W}_k = \{\, t \mid s_k \le t \le \tau_k \,\},
    \qquad
    s_k =
    \begin{cases}
        t_k^{q}, & \text{if \(k\) is the first response to its query},\\
        \tau_{k'} + 1, & \text{otherwise},
    \end{cases}
    \label{eq:stream-segment}
\end{equation}
where \(t_k^{q}\) denotes the query arrival step, \(\tau_k\) denotes the response trigger step, and \(k'\) indexes the preceding response to the same query. Control tokens preceding \(\mathcal{W}_k\) serve solely as context. Within each segment, the target control token is \(\langle s\rangle\) until sufficient visual evidence accumulates and \(\langle R\rangle\) at \(\tau_k\). For overlapping queries, shared steps retain their ground-truth control labels in each corresponding segment, including \(\langle R\rangle\) tokens triggered by other queries.

Most control steps are easily classified as silence, particularly those far from the trigger boundary. Consequently, uniform supervision disproportionately emphasizes trivial silence predictions. To address this imbalance, we propose \textbf{Segment-Balanced Focal Loss (SBFL)}, which we apply to active control tokens while retaining standard cross-entropy on answer tokens. Over a packed mini-batch of \(N\) supervised tokens (offline answers \(A\), online responses \(A_k\), and control tokens in \(\mathcal{W}_k\)), the total loss is:
\begin{equation}
    \mathcal{L}_{\mathrm{total}}
    = -\frac{1}{N} \sum_{i=1}^{N} w_i \log p_i,
    \qquad
    w_i =
    \begin{cases}
        \alpha_{y_i^*} (1 - p_i)^{\gamma}, & \text{for control tokens in } \mathcal{W}_k,\\
        1, & \text{otherwise},
    \end{cases}
    \label{eq:sbfl}
\end{equation}
where \(p_i = p_\theta(y_i^* \mid y_{<i})\) is the predicted probability of target token \(y_i^*\). We set \(\gamma = 2\) and let \(n_c\) denote the number of occurrences of class \(c \in \{\langle s\rangle, \langle R\rangle\}\) in \(\mathcal{W}_k\). When both classes are present, we assign inverse-frequency weights \(\alpha_c = |\mathcal{W}_k|/(2n_c)\), ensuring that each class contributes equally before focal modulation while preserving the total segment weight, \textit{i.e.}, \(\sum_{c} n_c \alpha_c = |\mathcal{W}_k|\). For the single-class case, we set \(\alpha_c = 1\).

\begin{figure}[t]
\centering
\includegraphics[width=\linewidth]{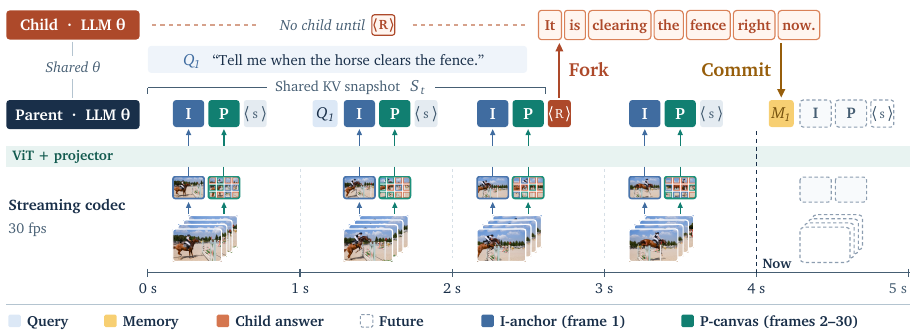}
\vspace{-5mm}
\caption{\textbf{Duplex streaming: codec canvases \(\times\) fork-and-commit.}
Every second, the codec turns all frames into an I-anchor and a P-canvas, and
the parent decodes \(\langle s\rangle\) or \(\langle R\rangle\). On
\(\langle R\rangle\), a child forked from \(S_t\) (shared KV, same \(\theta\))
answers while the parent keeps watching, and the answer is committed back as
memory \(M\).}
\vspace{-3mm}
\label{fig:ov25-streaming}
\end{figure}

\subsection{Duplex Inference with Fork-and-Commit}

During streaming inference, the parent stream maintains a context \(H_t\) comprising all tokens observed up to step \(t\), including visual canvases, user queries, and committed responses. After prefilling \(I_t\) and \(P_t\), the parent predicts a single control token:
\begin{equation}
    d_t \sim p_\theta(d \mid H_t),
    \qquad d_t \in \{\langle s\rangle, \langle R\rangle\},
\end{equation}
where \(\langle s\rangle\) indicates silence and \(\langle R\rangle\) triggers response generation. Upon emitting \(\langle R\rangle\), the parent freezes a snapshot of its context, \(S_t = H_t \oplus \langle R\rangle\), and forks a child decoder that inherits the KV cache and recurrent states associated with \(S_t\), avoiding redundant history encoding (Figure~\ref{fig:ov25-streaming}). The child shares the parent's parameters \(\theta\) and autoregressively generates a complete response:
\begin{equation}
    a_j \sim p_\theta(a \mid S_t, a_{<j}),
\end{equation}
while the parent continues to process incoming visual inputs at one-second intervals. Once generation is complete, the child's response is committed verbatim to the parent context as a memory block \(M\). Memory blocks are inserted in completion order immediately before the next step's visual canvases, ensuring that all subsequent decisions and responses have access to the committed information.
\section{Training Recipe}
\label{sec:training}

We initialize the vision encoder and language model of OV2.5
with OneVision-Encoder ViT~\citep{tang2026onevisionencoder}
and Qwen3.5~\citep{qwenteam2026qwen35}, respectively.
Training follows a progressive five stages:
adapter warm-up, vision--language alignment, multimodal pre-training,
long-video instruction tuning, and unified offline--online tuning.

\paragraph{Stage 0: Adapter Warm-Up}
We optimize only the newly initialized adapter on the 558K image--caption pairs
from LLaVA \citep{liu2023llava}, keeping both the vision encoder and the LLM frozen.
This stage aligns visual features with the LLM embedding space.

\paragraph{Stage 1: Vision--Language Alignment}
We unfreeze the vision encoder while keeping the LLM frozen, allowing the encoder to adapt to \(3\times3\) token merging and codec-native visual representations before joint optimization. The primary supervision consists of dense captions for 85M images from LLaVA-OneVision-1.5-Mid-Training-85M~\citep{an2025llavaov15}, supplemented with captioned 30--60\,s video clips from LLaVA-OneVision-2-Data~\citep{an2026llavaov2} and a small proportion of image instruction data. We encode a subset of the video clips as APC canvases to introduce codec-native representations early in training.

\paragraph{Stage 2: Multimodal Pre-Training}
We jointly optimize all model parameters to develop broad multimodal capabilities. We expand the Stage~1 training mixture with 260M recaptioned web images, visual grounding data from LocateAnything-Data~\citep{wang2026locateanything} reformulated as question-answering pairs, and captioned video clips of up to 180\,s. For APC-encoded videos, we vary encoding profiles and canvas budgets to expose the model to diverse bitrates and compression patterns.

\paragraph{Stage 3: Long-Video and Instruction Tuning} 
We extend the packed sequence length to 100K tokens and shift training supervision to long-form video understanding. We retain LLaVA-OneVision-1.5-Instruct-Data~\citep{an2025llavaov15} and the grounding subset of LocateAnything-Data to preserve image understanding capabilities. We further incorporate spatial reasoning, GUI understanding, object tracking, and temporal grounding tasks to strengthen spatiotemporal reasoning. LLaVA-Video-178K~\citep{zhang2024llavavideo} provides general video instruction data. Overall, long-form videos account for 43\% of the training samples at this stage.

\paragraph{Stage 4: Unified Offline--Online Tuning}
We jointly train on offline and streaming samples within the same mini-batches using a context length of 128K tokens. Streaming episodes account for 19\% of the training mixture and include delayed responses and event alerts from our \textbf{LLaVA-OneVision-2.5-Streaming-Data}, along with streaming captions and sports commentary. From OneStreamer-1M~\citep{zeng2026onestreamer}, we retain only the real-time question-answering and proactive interaction subsets and convert them into our unified streaming sequence format. The remaining training data maintain instruction-following capabilities across text, images, and videos, as well as long-form video comprehension. We extend the vocabulary with eight streaming protocol tokens and apply SBFL exclusively to streaming control tokens.

Starting from Stage~1, we train OV2.5 on both uniformly sampled
frames and APC canvases using the same training objectives,
enabling a single model to handle both input formats.
APC-encoded samples constitute approximately 20\% of the
training data in Stages~1 and~2, 35\% in Stage~3, and 30\%
in Stage~4, where most streaming episodes are encoded with APC.
We use Adam in Stage~0 and Muon in Stages~1--4, with a
peak learning rate of \(2\times10^{-5}\) and cosine decay
to \(10^{-6}\) across all stages.

\section{Experiments}
\label{sec:experiments}

\subsection{Experimental Setup}
\label{sec:exp-setup}

\begin{table}[t!]
\centering
\caption{\textbf{Offline video understanding.} OV2.5 uses codec-based inputs. We report mIoU for temporal grounding. VideoChat3-4B results are officially reported by~\cite{li2026videochat3}.}
\label{tab:main-video}
\papertablestyle
\begin{tabular}{@{}ll Y Y Y Y Y@{}}
\toprule
\multicolumn{2}{@{}l}{\multirow{2}{*}{Benchmark}}
  & \multicolumn{2}{c}{9B} & \multicolumn{3}{c@{}}{4B}\\
\cmidrule(lr){3-4}\cmidrule(l){5-7}
\multicolumn{2}{@{}l}{}
  & OV2.5 & Qwen3.5 & OV2.5 & Qwen3.5 & VideoChat3\\
\midrule
\multirow{8}{*}{\makecell[l]{General\\video}}
  & Video-MME\textsubscript{w/o sub}~\cite{fu2025videomme} & \best{74.3} & 73.0 & \best{71.9} & 71.7 & 70.1\\
  & Video-MME\textsubscript{w/ sub}~\cite{fu2025videomme} & \best{79.1} & 79.0 & 75.1 & \best{75.9} & 75.4\\
  & MVBench~\cite{li2024mvbench} & \best{77.2} & 67.1 & \best{75.5} & 64.0 & 69.1\\
  & NExT-QA\textsubscript{MC test}~\cite{xiao2021nextqa} & \best{88.4} & 82.3 & \best{86.4} & 80.7 & 80.5\\
  & TempCompass\textsubscript{MC}~\cite{liu2024tempcompass} & \best{81.7} & 73.7 & \best{79.7} & 73.4 & 75.6\\
  & Video-MME-v2~\cite{fu2026videommev2} & \best{25.6} & 22.8 & \best{17.2} & 15.5 & 13.1\\
  & EgoSchema\textsubscript{subset}~\cite{mangalam2023egoschema} & \best{78.2} & 67.4 & \best{79.8} & 68.2 & 51.4\\
  & Video-Index~\cite{song2026videoindex} & \best{30.5} & 24.9 & \best{29.3} & 19.6 & 14.3\\
\midrule
\multirow{7}{*}{\makecell[l]{High-FPS\\video}}
  & TOMATO~\cite{shangguan2025tomato} & \best{42.7} & 36.5 & \best{38.6} & 32.4 & 37.9\\
  & MotionBench~\cite{hong2025motionbench} & \best{66.4} & 64.5 & \best{64.2} & 60.1 & 61.7\\
  & FPS-Bench~\cite{choudhury2026fpsbench} & \best{33.2} & 29.6 & \best{31.9} & 25.1 & 28.6\\
  & VSTAT~\cite{yu2026vstat} & \best{37.8} & 36.4 & 32.6 & 33.2 & \best{35.7}\\
  & FastBench~\cite{hu2026fastbench} & \best{39.7} & 36.3 & \best{31.7} & 30.7 & 27.7\\
  & DIVE-Bench\textsubscript{Edu}~\cite{zhang2026divebench} & \best{21.4} & 14.9 & \best{22.0} & 19.4 & 20.0\\
  & Moment-Video~\cite{liu2026momentvideo} & 25.7 & \best{26.0} & \best{23.7} & 21.0 & 21.6\\
\midrule
\multirow{4}{*}{\makecell[l]{Long\\video}}
  & LVBench~\cite{wang2025lvbench} & \best{64.3} & 61.5 & \best{61.6} & 56.5 & 56.7\\
  & MLVU\textsubscript{dev}~\cite{zhou2025mlvu} & \best{79.5} & 78.3 & \best{77.5} & 73.8 & 73.5\\
  & LongVideoBench\textsubscript{val}~\cite{wu2024longvideobench} & \best{71.7} & 68.1 & \best{71.4} & 62.7 & 60.8\\
  & VideoEval-Pro~\cite{ma2026videoevalpro} & \best{66.6} & 62.5 & \best{65.1} & 62.8 & 60.7\\
\midrule
\multirow{4}{*}{\makecell[l]{Temporal\\grounding}}
  & ActivityNet\textsubscript{TimeLens}~\cite{zhang2025timelens} & \best{61.7} & 51.5 & \best{61.6} & 53.8 & 54.6\\
  & Charades\textsubscript{TimeLens}~\cite{zhang2025timelens} & \best{60.5} & 49.8 & \best{62.8} & 48.1 & 56.1\\
  & QVHighlights\textsubscript{TimeLens}~\cite{zhang2025timelens} & \best{71.3} & 58.6 & \best{71.3} & 67.5 & 67.0\\
  & JumpScore\textsubscript{mAP}~\cite{an2026llavaov2} & \best{86.1} & 27.1 & \best{85.5} & 33.6 & 23.2\\
\bottomrule
\end{tabular}
\vspace{-3mm}
\end{table}

\paragraph{Baselines}
For offline video and image evaluation, our primary baseline is Qwen3.5 at
matched parameter scales \citep{qwenteam2026qwen35}. Because it shares OV2.5's
language backbone, this comparison directly isolates the contributions of our
visual pathway and training recipe; we evaluate Qwen3.5 under the same
evaluation pipeline as OV2.5 with thinking mode disabled. We also include
VideoChat3-4B \citep{li2026videochat3}, a recent video model supporting
streaming inference, using its officially reported results for offline
benchmarks; most of its streaming results are obtained from our own
evaluation (Table~\ref{tab:main-streaming}). For streaming
evaluation, we compare against interactive video models including
MOSS-VL-Realtime-11B \citep{wang2026mossvl}, JoyAI-VL-Interaction-8B
\citep{yao2026joyaivl}, and VideoChat3-4B, all of which rely on sparse
1--4\,fps frame sampling.

\paragraph{Benchmarks}
Offline video evaluation spans 23 benchmarks across four categories: general video understanding, high-frame-rate and
fine-grained motion, long-form video, and temporal grounding (reported in
mIoU). Streaming evaluation assesses real-time perception, backward tracing,
and forward responding on OVO-Bench \citep{li2025ovobench} and StreamingBench
\citep{lin2024streamingbench}, alongside proactive and interactive responding
on OmniMMI \citep{wang2025omnimmi}, ProactiveVideoQA
\citep{wang2025proactivevideoqa}, InteractionBench
\citep{song2026interactionbench}, and StreamArena
\citep{zhang2026streamarena}. Finally, image
evaluation encompasses 15 benchmarks targeting general perception, reading,
grounding, and spatial reasoning.

\paragraph{Input protocol.}
For offline video, OV2.5 uses APC canvases with task-specific budgets
ranging from 64 to 1{,}024 canvases. For live video,
OV2.5 processes codec streams at up to 30\,fps with one I-anchor and one
P-window per second. Qwen3.5 uses uniformly sampled frames.
For each model, we report the best score across configurations that vary
the number of frames or canvases and the input pixel budget. The search
grid for Qwen3.5 is at least as large as that for OV2.5 (\textit{e.g.}, 27 versus
16 configurations on LVBench at 4B). 

\paragraph{Evaluation details.}
Each result is obtained from a single run with greedy decoding.
Multiple-choice responses are scored using rule-based answer extraction.
Where extraction may misinterpret free-form responses, an LLM judge also
evaluates both models' outputs against the references. For each model,
we report the higher of its rule-based and judge-based scores.

\begin{table}[t]
\centering
\caption{Streaming video understanding. OV2.5 uses codec input at up to 30\,fps, while the other models sample frames at 1--4\,fps. VideoChat3-4B results are primarily obtained from our own evaluation. The 8B+ group includes OV2.5-9B, MOSS-VL-Realtime-11B, and JoyAI-VL-Interaction-8B. \textbf{Bold} indicates the best result within each group. ProactiveVideoQA reports the mean PAUC across four subsets.}
\label{tab:main-streaming}
\papertablestyle
\begin{tabular}{@{}ll Y Y Y Y Y@{}}
\toprule
\multicolumn{2}{@{}l}{\multirow{2}{*}{Benchmark}}
  & \multicolumn{3}{c}{8B+} & \multicolumn{2}{c@{}}{4B}\\
\cmidrule(lr){3-5}\cmidrule(l){6-7}
\multicolumn{2}{@{}l}{}
  & OV2.5 & MOSS-VL & JoyAI-VL & OV2.5 & VideoChat3\\
\midrule
\multirow{4}{*}{OVO-Bench~\cite{li2025ovobench}}
  & RTVP & \best{82.1} & 75.9 & 76.4 & \best{81.0} & 74.6\\
  & BT & 70.9 & \best{72.6} & 53.3 & \best{68.8} & 48.9\\
  & FAR & \best{62.9} & 62.1 & 54.6 & \best{60.7} & 49.1\\
\cmidrule{2-7}
  & Overall & \best{72.0} & 70.2 & 61.4 & \best{70.2} & 57.5\\
\midrule
\multirow{6}{*}{StreamingBench~\cite{lin2024streamingbench}}
  & RTVU & \best{86.0} & 82.9 & 83.2 & \best{85.3} & 83.0\\
  & MCU & \best{42.8} & -- & 37.2 & \best{36.8} & 26.8\\
  & ACU & \best{67.6} & -- & 51.6 & \best{67.6} & 46.8\\
  & SQA & \best{65.6} & 50.4 & 53.6 & \best{54.8} & 48.4\\
  & PO & 52.4 & \best{60.0} & 39.6 & \best{63.6} & 40.0\\
  & CU & \best{57.1} & 56.4 & 45.5 & \best{55.7} & 40.5\\
\midrule
\multirow{4}{*}{\makecell[l]{Proactive \&\\interactive}}
  & OmniMMI\textsubscript{PA}~\cite{wang2025omnimmi} & \best{68.5} & 66.0 & 13.5 & \best{68.5} & 40.0\\
  & ProactiveVideoQA~\cite{wang2025proactivevideoqa} & 37.2 & \best{47.2} & 37.0 & 33.1 & \best{37.6}\\
  & InteractionBench\textsubscript{Total}~\cite{song2026interactionbench} & 36.3 & -- & -- & \best{38.6} & 31.1\\
  & StreamArena\textsubscript{Pro}~\cite{zhang2026streamarena} & \best{30.7} & 11.8 & 9.4 & 25.5 & --\\
\bottomrule
\end{tabular}
\vspace{-3mm}
\end{table}

\subsection{Offline Video Understanding}
\label{sec:exp-offline}

Table~\ref{tab:main-video} shows that OV2.5 leads on 22 of 23 benchmarks at 9B and
21 of 23 at 4B. On \emph{general video}, the largest margins appear on
benchmarks that require fine temporal detail within short clips: OV2.5-9B
exceeds Qwen3.5-9B by 10.1 points on MVBench, 8.0 on TempCompass, and 10.8 on
EgoSchema, while the gap on Video-MME is small (74.3 vs.\ 73.0 without
subtitles). On \emph{high-frame-rate} benchmarks, codec input carries motion
between sampled frames that uniform sampling misses, giving gains of 6.2 points
on TOMATO, 3.6 on FPS-Bench, and 3.4 on FastBench at 9B. In this group,
OV2.5-9B trails Qwen3.5-9B only on Moment-Video (25.7 vs.\ 26.0), and
VideoChat3-4B leads on VSTAT at 4B. On \emph{long video}, OV2.5 improves on
all four benchmarks, most at 4B (\textit{e.g.}, 71.4 vs.\ 62.7 on LongVideoBench),
as canvases cover long videos with fewer tokens than sampled frames.
\emph{Temporal grounding} shows the largest gains: OV2.5-9B improves mIoU by
10.2 points on ActivityNet, 10.7 on Charades, and 12.7 on QVHighlights, and
reaches 86.1 mAP on JumpScore, where Qwen3.5-9B scores 27.1.

\subsection{Streaming Video Understanding}
\label{sec:exp-streaming}

Table~\ref{tab:main-streaming} compares OV2.5, which processes codec streams
at up to 30\,fps, with baselines that sample video at 1--4\,fps. OV2.5-9B
achieves the highest overall score on OVO-Bench (72.0), exceeding
MOSS-VL-11B (70.2). It also leads on real-time perception across
OVO-Bench (82.1 RTVP) and StreamingBench (86.0 RTVU), and achieves the
highest reported scores on sequential QA (65.6 SQA) and
StreamArena$_{\mathrm{Pro}}$ (30.7).
OV2.5-4B matches MOSS-VL-11B on OVO-Bench overall (70.2) and achieves
the highest reported scores on StreamingBench proactive output
(63.6 PO) and InteractionBench$_{\mathrm{Total}}$ (38.6). Both OV2.5
variants tie for the highest score on OmniMMI$_{\mathrm{PA}}$ (68.5).
MOSS-VL-11B leads on backward tracing (72.6 vs.\ 70.9 for OV2.5-9B)
and ProactiveVideoQA (47.2 vs.\ 37.2).

\begin{figure}[t!]
\centering
\includegraphics[width=\linewidth]{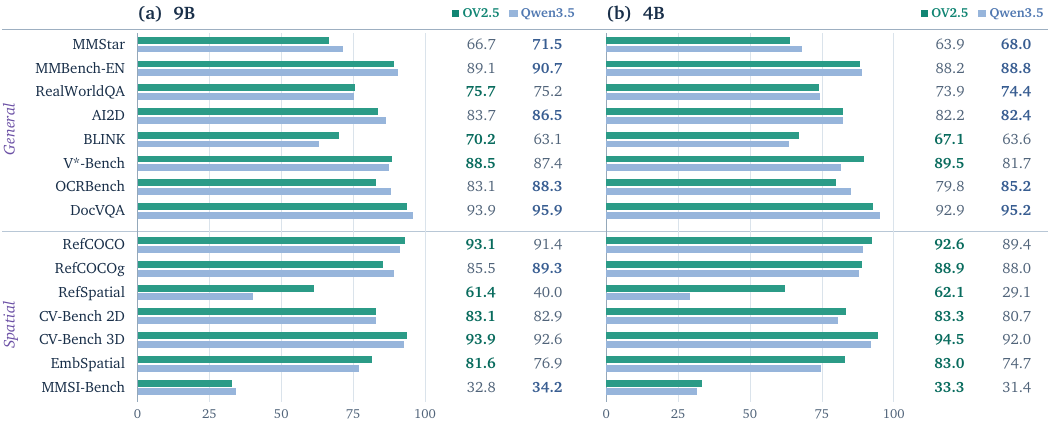}
\vspace{-7mm}
\caption{Image understanding performance comparison between OV2.5 and Qwen3.5 at 9B and 4B scale.}
\vspace{-3mm}
\label{fig:main-image}
\end{figure}

\subsection{Image Understanding}
\label{sec:exp-image}

Despite its emphasis on video understanding, OV2.5 remains competitive with Qwen3.5 across a broad range of image benchmarks. As shown in Figure~\ref{fig:main-image}, OV2.5 outperforms Qwen3.5 on five of seven visual grounding and spatial reasoning benchmarks at the 9B scale and on all seven at the 4B scale. Notable gains include RefSpatial-Bench (61.4 vs.\ 40.0) and EmbSpatial (81.6 vs.\ 76.9) at the 9B scale. On general visual perception benchmarks, OV2.5 outperforms Qwen3.5 on BLINK and V$^*$-Bench but underperforms on OCRBench (83.1 vs.\ 88.3) and DocVQA (93.9 vs.\ 95.9). The performance gap on text-intensive benchmarks may stem from the adapter's \(3\times3\) spatial token merging, which compresses nine visual patches into a single token representing a \(48\times48\) pixel region. While this design substantially reduces visual token consumption for long-form video understanding and full-frame-rate streaming, it may compromise the model's ability to distinguish fine-grained textual details.
\section{Analysis}
\label{sec:analysis}
\subsection{Visual Token Efficiency}
\label{sec:exp-efficiency}

Figure~\ref{fig:codec-pareto} compares the visual token efficiency of
codec-based OV2.5-9B and frame-based Qwen3.5-9B across ten video
benchmarks. OV2.5-9B achieves higher peak scores on all ten benchmarks
while requiring \(2.3\text{--}24.1\times\) fewer visual tokens to
match or exceed Qwen3.5-9B's peak performance. The gains are particularly pronounced in temporal grounding. On QVHighlights, OV2.5-9B achieves 60.1 mIoU with only 1,055 tokens,
surpassing Qwen3.5-9B's peak of 58.6 with 25,404 tokens.
On Charades, increasing Qwen3.5-9B's sampling rate from 8 to 24\,fps
more than doubles token consumption but improves mIoU by only
0.7 points. OV2.5-9B exceeds this score with just 3.6K tokens.

\finding{}{\faBookmark~~Codec-based tokenization enables efficient high-frame-rate
video understanding, with particularly strong gains in temporal
grounding, where OV2.5-9B requires \(11.4\text{--}24.1\times\) fewer
visual tokens to surpass Qwen3.5-9B's peak performance.}

\subsection{Effectiveness of Adaptive Peak-Canvas}
\label{sec:codec-ablation}

We compare APC with the \emph{Readiness} policy of OV2.0 using
the same 4B architecture (OV2.5 vision encoder and projector
with Qwen3.5-4B-Base). For each video, we match the number of
I-anchors \(I\) and total canvases \(C\) to ensure identical
visual token budgets. Starting from a shared frozen-ViT warm-up
checkpoint, we train all parameters for one epoch (4,497 steps)
on 79,800 video QA samples, including temporal grounding
data~\citep{zhu2026timelens2}, with identical optimization
settings, data ordering, and random seeds.

\begin{wrapfigure}{r}{0.48\linewidth}
\small
\centering
\includegraphics[width=\linewidth]{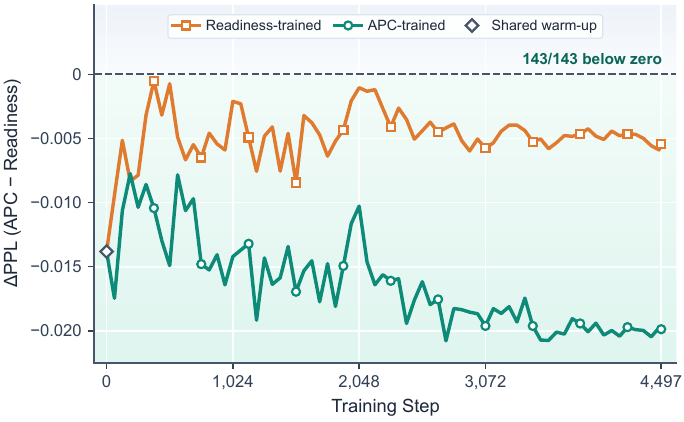}
\vspace{-5mm}
\caption{\textbf{Input effect at fixed weights.}
Values below zero indicate lower validation PPL with APC.}
\label{fig:codec-4b-dense-ppl}
\end{wrapfigure}

\vspace{-3mm}
\paragraph{Validation Perplexity.}
To disentangle the effects of APC at inference and during
training, we evaluate each checkpoint under both tokenization
policies. We measure validation perplexity (PPL) on 512 held-out
videos every 64 steps and at the final step. As shown in
Figure~\ref{fig:codec-4b-dense-ppl}, switching from
\emph{Readiness} to APC at fixed model weights reduces PPL
across \textbf{all 143 checkpoints}, regardless of the
tokenization policy used during training. At the final
checkpoint, switching to APC inputs alone reduces PPL from
1.2297 to 1.2243 (\(-0.0054\)). Training with APC further
reduces PPL to 1.2177 (\(-0.0066\)), yielding a total
reduction of 0.0120. When training and evaluation use the
same policy, APC consistently achieves lower PPL at all
60 checkpoints from step 768 onward.

\begin{figure}[t]
\centering
\includegraphics[width=\linewidth]{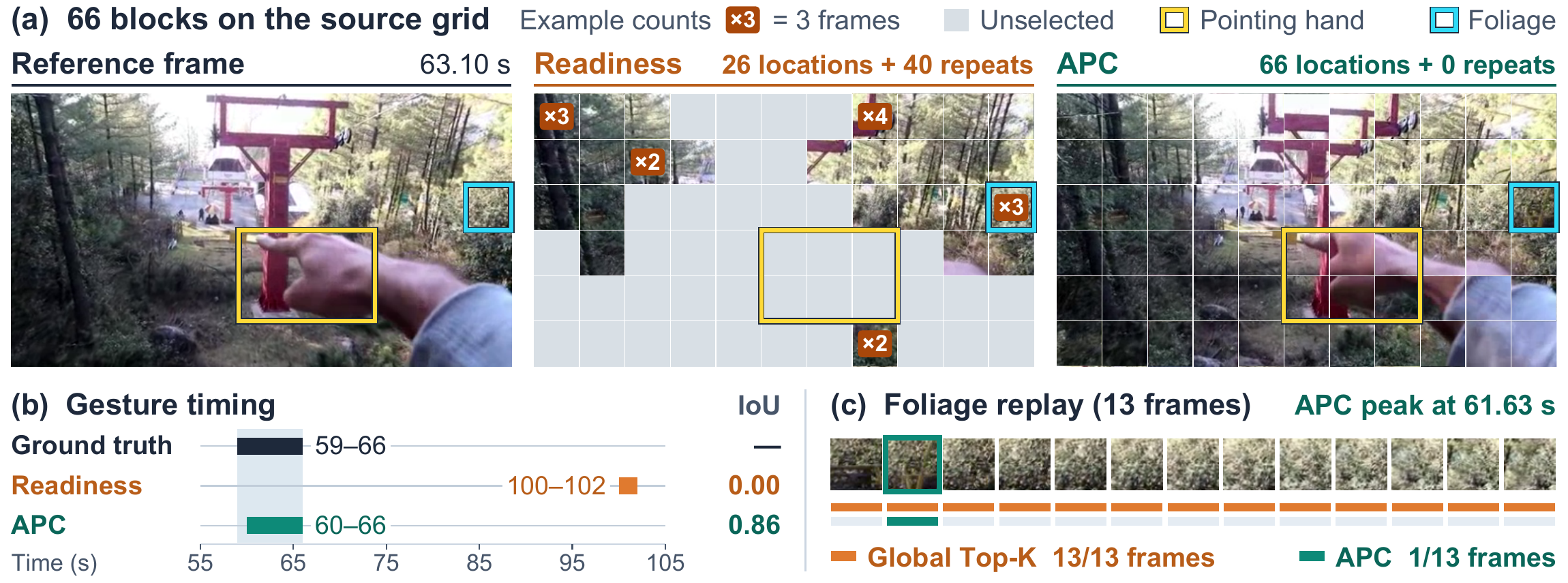}
\caption{\textbf{Localizing a pointing gesture in QVHighlights.}
\textbf{(a)} We map the 66 blocks of each P-canvas to their source locations.
At each covered location, we show the selected block closest to 63.10\,s.
Orange labels give the total number of selections at five example locations,
including the block shown.
\textbf{(b)} Full-clip predictions and the annotated gesture (shaded, 59--66\,s).
\textbf{(c)} In a separate replay using identical frames and scores, global
Top-\(K\) selects the cyan foliage cell in all 13 frames (orange bars).
APC selects it once at 61.63\,s (green bar).}
\label{fig:codec-pointing}
\vspace{-3mm}
\end{figure}

\paragraph{Spatial Coverage and Redundancy.}
We investigate how APC's per-location peak selection preserves
visual evidence for short-duration events on
QVHighlights~\citep{lei2021qvhighlights}. Across 239 short-event
queries for which neither policy places an I-anchor within the
annotated event interval, APC improves spatial coverage in
182 cases (76\%), increasing mean event-grid coverage from
38.3\% to 54.9\%. Figure~\ref{fig:codec-pointing} illustrates this advantage through
a pointing-gesture example evaluated with the same 4B Instruct
model under matched canvas budgets. Neither policy places an
I-anchor within the ground-truth interval (59--66\,s), making
P-block selection critical for capturing the gesture. Given a
budget of 66 blocks, \emph{Readiness} covers only 26 distinct
spatial locations and misses the pointing hand, resulting in
an incorrect prediction (100--102\,s, IoU 0.00). APC covers
all 66 locations, preserves the pointing hand, and accurately
localizes the gesture (60--66\,s, IoU 0.86). A controlled replay using identical frames and bit-cost scores
reveals the source of this discrepancy. Global Top-\(K\)
selection repeatedly allocates blocks to the same region of
swaying background foliage across all 13 frames, whereas APC
retains only its highest-cost observation. By eliminating
redundant spatial selections, APC preserves localized and
transient visual cues that would otherwise be overlooked
under a fixed token budget.

\finding{}{\faBookmark~~APC reduces spatial redundancy and improves the
preservation of transient visual evidence under a fixed token
budget, increasing mean event-grid coverage from 38.3\% to
54.9\% on short-duration events in QVHighlights.}

\subsection{Streaming Perception Latency}
\label{sec:streaming-latency}

Most proactive streaming benchmarks involve short responses at
1\,fps, masking the perception latency of serial decoding.
We therefore investigate how perception latency scales with
response length and input frame rate. We compare fork-and-commit
against a serial baseline that queues incoming frames during
decoding without additional memory prefill. Both methods use
identical model weights, the same vLLM runtime, and 32 visual
tokens per frame (100K pixels) on a single A800-80GB GPU.
We report the median of three runs and define a frame as late
when its delay exceeds one frame interval.

\begin{figure}[t]
\centering
\includegraphics[width=0.68\linewidth]{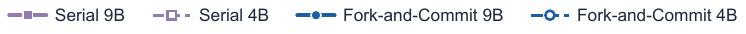}\\[3pt]
\begin{subfigure}[t]{0.503\linewidth}
  \centering
  \includegraphics[width=\linewidth]{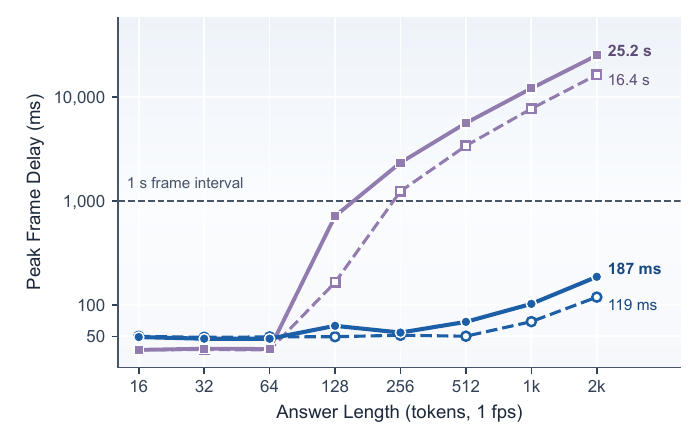}
  \vspace{-7mm}
  \subcaption{Peak frame delay vs.\ answer length (1\,fps).}
  \label{fig:streaming-latency-a}
\end{subfigure}%
\hfill%
\begin{subfigure}[t]{0.481\linewidth}
  \centering
  \includegraphics[width=\linewidth]{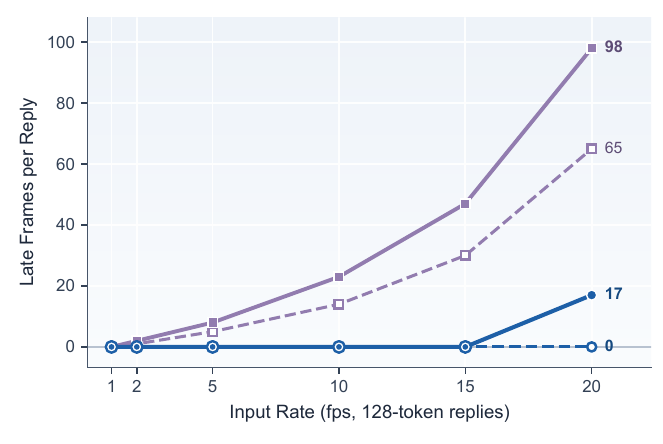}
  \vspace{-7mm}
  \subcaption{Late frames per reply vs.\ input rate (128 tokens).}
  \label{fig:streaming-latency-b}
\end{subfigure}
\vspace{-2mm}
\caption{\textbf{Streaming perception latency on OV2.5-4B and OV2.5-9B}
(single A800-80GB GPU, median of three runs). \textbf{(a)} Peak frame delay vs.\
reply length at 1\,fps: serial blocking climbs to 16.4--25.2\,s, while
fork-and-commit stays within 119--187\,ms with zero late frames.
\textbf{(b)} Late frames per 128-token reply across 1--20\,fps (a frame is late
when its delay exceeds one frame interval); both fork-and-commit curves stay at
zero through 15\,fps.}
\vspace{-3mm}
\label{fig:streaming-latency}
\end{figure}

\paragraph{Impact of Response Length.}
As shown in Figure~\ref{fig:streaming-latency-a}, at 1\,fps,
peak frame delay under serial execution increases approximately
linearly with response length once decoding exceeds the frame
interval. At 2,048 tokens, the delay reaches 16.4\,s on
OV2.5-4B and 25.2\,s on OV2.5-9B. By processing incoming frames
concurrently with response generation, fork-and-commit reduces
these delays to 119\,ms and 187\,ms, respectively, achieving
a \textbf{\(135\text{--}137\times\) reduction} with less than
3\% decoding overhead. Neither model misses a frame deadline
across response lengths from 16 to 2,048 tokens.

\paragraph{Impact of Input Frame Rate.}
Figure~\ref{fig:streaming-latency-b} examines the effect of
increasing input rates with a fixed response length of 128 tokens.
Fork-and-commit maintains \textbf{zero late frames} on both models
at up to 15\,fps, where serial execution incurs 30 and 47 late
frames per response on OV2.5-4B and OV2.5-9B, respectively.
At 20\,fps, fork-and-commit reduces late frames from 65 to 0 on
OV2.5-4B and from 98 to 17 on OV2.5-9B, even as the frame
interval approaches the processing time of the 9B parent stream.

\finding{}{\faBookmark~~Fork-and-commit enables low-latency visual perception
during long-form response generation and high-frame-rate streaming,
reducing peak frame delay by over \(100\times\) at 2,048 tokens
and meeting all frame deadlines at up to 15\,fps for 128-token
responses.}

\section{Related Work}
\label{sec:related}

\subsection{Codec-Native Video Tokenization}

Most video encoders operate on decoded RGB frames, overlooking the motion vectors and residuals readily available in compressed video bitstreams. Recent work exploits these codec signals to improve the efficiency of video representation. CoPE-VideoLM~\citep{sarkar2026cope} directly encodes motion vectors and residuals, while AdaCodec~\citep{hou2026adacodec} allocates full visual token budgets to frames with high predictive costs. RESUME~\citep{zhang2026resume} incorporates motion and residual cues into recurrent visual state updates, and JoyInside-Perception-VL~\citep{hu2026joyinside} distills a predictive encoder from a teacher with access to fully decoded frames. A complementary line of research uses codec signals to select and assemble RGB patches into structured visual canvases. OneVision-Encoder~\citep{tang2026onevisionencoder} introduces codec-guided patch selection at the vision encoder level, which LLaVA-OneVision-2 (OV2.0)~\citep{an2026llavaov2} extends to vision-language models through I/P canvases. Similarly, Mage-VL~\citep{yang2026magevl} organizes selected patches into fixed-group canvases, while CoVisco~\citep{liu2026covisco} propagates information across segments via abstract tokens. Despite its effectiveness, OV2.0's \emph{Readiness} policy relies on a clip-level threshold, resulting in variable token budgets across videos and precluding causal streaming. Its group-wise top-$K$ selection also tends to concentrate on high-motion regions, leaving less dynamic regions underrepresented. To address these limitations, we introduce \textbf{Adaptive Peak-Canvas (APC)}, which decouples temporal budget allocation from spatial block selection. For offline video understanding, APC adaptively distributes a fixed number of P-windows according to coding costs and selects the highest-cost observation at each spatial location within each window, preserving its original spatiotemporal coordinates. For causal streaming, APC applies the same selection rule to construct one I-anchor and one P-canvas per second, ensuring full spatial coverage under a fixed token budget.

\subsection{Offline Video Understanding}
Most open-source video VLMs, such as LLaVA-OneVision~\citep{li2025llavaonevision}, LLaVA-Video~\citep{zhang2024llavavideo}, Qwen3.5~\citep{qwenteam2026qwen35}, InternVL3~\citep{zhu2025internvl3}, Molmo2~\citep{clark2026molmo2}, and VideoChat3~\citep{li2026videochat3}, rely on uniform frame sampling for video tokenization. While uniform sampling preserves spatial detail in individual frames, its token cost scales linearly with the sampling rate, imposing a trade-off between temporal resolution and video duration under a fixed context budget. To improve long-video efficiency, LoHi~\citep{dong2026lohi} combines dense low-resolution frames with sparse high-resolution frames, while MassVID~\citep{tang2026massvid} adaptively allocates token budgets across frames and aggregates visual tokens in the LLM's key-value space. EMA~\citep{zhao2025ema} and AuroraLong~\citep{xu2025auroralong} maintain compact temporal representations through motion-aware and recurrent updates, respectively. Beyond long-video efficiency, sparse sampling limits the ability to capture transient events and rapid motion. Recent benchmarks, including FPS-Bench~\citep{choudhury2026fpsbench}, DIVE-Bench~\citep{zhang2026divebench}, Moment-Video~\citep{liu2026momentvideo}, and VideoACE~\citep{zhang2026videoace}, explicitly evaluate fine-grained temporal perception and high-frequency motion understanding. In temporal grounding, TimeLens2~\citep{zhu2026timelens2} introduces supervision over sets of evidence intervals, while evidence-dependence audits~\citep{jin2026groundingevidence} assess grounding reliability by measuring how perturbations to event frames affect the likelihood of annotated intervals. OV2.5 addresses these challenges by directly integrating APC-generated I/P canvases into a standard VLM backbone, improving performance across general video understanding, long-video reasoning, high-FPS motion perception, and temporal grounding while preserving native image and spatial fidelity.

\subsection{Streaming Video Understanding and Interaction}

Interactive video understanding requires models to determine when to respond based solely on current and past observations. VideoLLM-online~\citep{chen2024videollmonline}, AURA~\citep{lu2026aura}, JoyAI-VL~\citep{yao2026joyaivl}, and VideoChat3~\citep{li2026videochat3} learn response timing from causal video streams, typically sampled at 1--4\,fps. Mage-VL~\citep{yang2026magevl} and BLIP-Live-Jev~\citep{ranasinghe2026bliplivejev} employ dedicated trigger modules to determine when to initiate response generation. Other approaches focus on optimizing response timing through training objectives and policy learning. OneStreamer~\citep{zeng2026onestreamer} selectively supervises waiting states, BLIP-Live~\citep{ranasinghe2026bliplive} jointly optimizes timeliness and trigger precision, and TurnWise~\citep{dong2026turnwise} introduces turn-level credit assignment in reinforcement learning. StreamAPD~\citep{liu2026streamapd} distills an agentic streaming policy into an offline model, while EfficientStream~\citep{heakl2026efficientstream} extends training trajectories beyond response completion to suppress premature and redundant responses. Beyond response timing, maintaining continuous visual perception during response generation poses a distinct architectural challenge. MOSS-VL~\citep{wang2026mossvl} integrates incoming visual features through cross-attention with dedicated streaming weights, while MIRAGE~\citep{boehle2026mirage} processes one frame at a time and retains historical context through structured text tokens. Aero Realtime~\citep{zhang2026aerorealtime} aligns inputs and outputs on a shared temporal grid, and SyncPro~\citep{tian2026syncpro} employs specialized adapters for evidence tracking and response generation over a shared causal history. Recent benchmarks, including OVO-Bench, StreamingBench, OmniMMI, InteractionBench, StreamArena, FastBench, SVUBench, and MemInStream, collectively evaluate causal perception, proactive response timing, rapid visual dynamics, and long-term memory~\citep{li2025ovobench,lin2024streamingbench,wang2025omnimmi,song2026interactionbench,zhang2026streamarena,hu2026fastbench,liang2026svubench,he2026meminstream}. OV2.5 integrates 30\,fps codec-native perception with fork-and-commit duplex execution, decoupling continuous visual perception from response generation within a single model. A persistent parent stream continuously processes incoming video and determines when to respond, while a child decoder generates a complete response from a frozen snapshot of the parent state and commits it back as memory. By preserving the sequence structure of offline video QA, this design enables joint offline--online training with Segment-Balanced Focal Loss (SBFL) without requiring auxiliary trigger modules or separate model weights.

\section{Conclusion}
\label{sec:conclusion}

We present \textbf{LLaVA-OneVision-2.5 (OV2.5)}, a step toward multimodal intelligence that continuously perceives and reasons about a changing world. By combining codec-native visual tokenization with a fork-and-commit architecture, OV2.5 unifies offline and streaming video understanding, supports full-frame-rate streaming at up to 30\,fps, and maintains uninterrupted visual perception during response generation. Extensive experiments demonstrate that even compact 4B and 9B models achieve strong performance across offline video understanding, streaming perception, and spatial reasoning, while substantially improving visual token efficiency and reducing perception latency. We believe that continuous perception is fundamental to the next generation of multimodal agents. As these agents increasingly interact with dynamic digital and physical environments, their ability to perceive the evolving world while reasoning and responding becomes essential. By releasing our models, data, and code, we aim to advance research toward full-frame-rate streaming intelligence.
\section*{Contributions and Acknowledgments}
\label{sec:contributors}
We thank everyone who contributed to this work, including those whose names do not appear in the paper. We are grateful for their time, effort, and support.

\noindent
\begin{minipage}[t]{0.74\textwidth}
\raggedright
\textbf{Contributors}\\
{\color{gray}\small Core contributors are in bold.}

\vspace{2pt}
\noindent
\begin{minipage}[t]{0.32\linewidth}
\begin{itemize}[noitemsep,topsep=2pt,leftmargin=*]
\item \textbf{Yin Xie}
\item \textbf{Yunyao Yan}
\item \textbf{Weisong Liu}
\item \textbf{Feilong Tang}
\item \textbf{Zijun Li}
\item \textbf{Kaicheng Yang}
\item \textbf{Yize Liu}
\item Weiyang Jin
\item Xinjie Zhang
\item Xiaoyi Zhang
\item Xiangru Chen
\item Yifei Shen
\end{itemize}
\end{minipage}\hfill
\begin{minipage}[t]{0.32\linewidth}
\begin{itemize}[noitemsep,topsep=2pt,leftmargin=*]
\item Han Wang
\item Senqiao Yang
\item Ming Hu
\item Xiang An
\item Manyuan Zhang
\item Liangchen Liu
\item Ruqi Huang
\item Zheyu Yang
\item Zhangquan Chen
\item Yuwei Niu
\item Bin Qin
\item Zimin Ran
\end{itemize}
\end{minipage}\hfill
\begin{minipage}[t]{0.32\linewidth}
\begin{itemize}[noitemsep,topsep=2pt,leftmargin=*]
\item Sihan Xu
\item Zerui Chen
\item Xiuwei Zhao
\item Changrui Chen
\item Dehua Song
\item Keming Wu
\item De Song
\item Mengdi Xu
\item Zongyuan Ge
\item Ziwei Liu
\end{itemize}
\end{minipage}
\end{minipage}\hfill
\begin{minipage}[t]{0.22\textwidth}
\raggedright
\textbf{Project Leaders}

\begin{itemize}[noitemsep,topsep=2pt,leftmargin=*]
\item Ziyong Feng
\item Jiankang Deng
\end{itemize}
\end{minipage}

\clearpage
\bibliography{references}

\end{document}